\documentclass{article}

\usepackage{arxiv}

\usepackage[utf8]{inputenc}
\usepackage[T1]{fontenc}
\usepackage{microtype}
\usepackage{graphicx}
\usepackage{subcaption}
\usepackage{booktabs}
\usepackage{tabularx}
\usepackage{amsmath}
\usepackage{xcolor}
\usepackage{listings}
\usepackage{natbib}

\graphicspath{{images/}}

\defcitealias{lightning2019}{Falcon et~al., 2019}

\newcommand{\libname}{GraphSim}

\title{\libname: A Library for GNN-based Rigid-Body Physics Prediction}

\author[1]{Zongyao Yi}
\author[2]{Joachim Hertzberg}
\author[1,2]{Martin Atzmueller}
\affil[1]{German Research Center for Artificial
    Intelligence, DFKI Niedersachsen}
\affil[2]{Osnabr\"uck University, Institute of Computer
    Science}

\date{}

\begin{document}
\maketitle

\begin{abstract}
Graph neural network (GNN) simulators predict the motion of rigid objects in contact by encoding a
scene as a graph of interacting mesh or object nodes and processing it with
message passing. This encode-process-decode pipeline is shared by several published methods,
but only as separate codebases, if publicly available at all, which makes them hard to compare and benchmark. We present \libname, a PyTorch library in which these GNN
models share one common pipeline with interchangeable graph building methods and
decoding specifications. The models can therefore be directly compared and serve as baselines for new methods. Furthermore, the pipeline is designed for batched simulation in practical robotics use cases, such as sampling-based MPC and filtering. GraphSim currently supports two types of scenarios: colliding rigid objects under gravity and robotic contact-rich manipulation. For the rigid-fall scenario, we adapt the Kubric MOVi dataset generator for training and develop a physical plausibility probe suite for evaluation, extending the evaluation metrics beyond trajectory-level accuracy. To demonstrate its application on robotic manipulation, \libname~integrates the simulation pipeline with an MPC agent and a particle filter for control and state estimation in a peg insertion task. Code and datasets are publicly available as open source: \url{https://github.com/jongyaoY/graph-sim}.
\end{abstract}

\section{Introduction}
GNN simulators were originally developed to predict the motion of objects falling and colliding
under gravity~\citep{allen2022fignet,pfaff2021meshgraphnet}, and were later extended to robotics applications~\citep{yi2025learning,yi2026socket} to predict the motion of a
robot end-effector and the force-torque readings. Despite these different application domains, the models rely on the
same operation stack: scene parsing, contact detection, graph building, forward pass through an encode-process-decode (EPD) network, and decoding of
the network outputs. Yet each method implements this stack in its own codebase, and comparing a new method against them requires reimplementation of the baselines.

\libname\ provides this common stack in the form of one pipeline
(Fig.~\ref{fig:gnn_backend}), in which the methods differ only in their graph
building and decoding specifications, so they can be compared directly. Furthermore, new methods can be implemented in the same pipeline. The library is built with two scenarios in mind: rigid-fall object motion prediction as well as robot end-effector motion and wrench predictions. For the former, we intend to provide an easy-to-use baseline for other learnable/GNN simulators to compare with, together with a probe suite that evaluates physical plausibility. For the latter, the library offers efficient batched simulation, integrated with sampling-based MPC and filtering, as demonstrated on a peg insertion task.

\begin{figure}[t]
  \centering
  \includegraphics{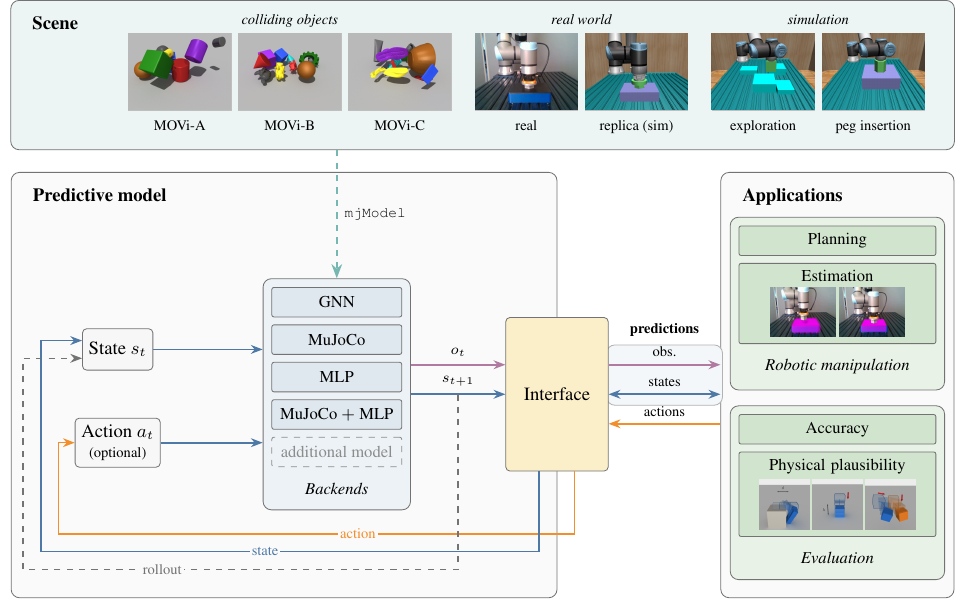}
  \caption{The \libname\ framework. The interface unifies learnable and analytic simulators, and provides a common
  access point for the applications to call
  one-step or multi-step physical predictions on various scenes.}
  \label{fig:pipeline}
\end{figure}

The contributions of \libname~are summarized as follows:
\begin{itemize}
  \item implementations of
        MeshGraphNet,
        FIGNet, and
        Act-FIGNet in a unified pipeline, with interchangeable graph builders and decoding processes corresponding to their respective methods;
  \item a common interface wrapping the prediction step for downstream applications (e.g., physical plausibility evaluation, MPC, and filtering), shared across GNN models, learned baselines, and analytic simulators (Fig.~\ref{fig:pipeline});
  \item a probe suite to evaluate the learned simulator's physical
        plausibility;
  \item integration of the predictive models with model-based control and state estimation;
  \item a simulated replica of a real-world robot setup together with its real-world recordings for training and evaluation.

\end{itemize}

\section{Related Work and Implemented Methods}
\libname\ implements three GNN models that share the same encode-process-decode prediction
pipeline. MeshGraphNet~\citep{pfaff2021meshgraphnet} learns
mesh-based simulation with a graph of mesh nodes and edges.
FIGNet~\citep{allen2022fignet} extends it by modeling collisions as interactions between mesh faces instead of mesh nodes.
Act-FIGNet~\citep{yi2025learning, yi2026socket} adopts the contact representation of FIGNet and adds action conditioning for contact-rich manipulation. It predicts the end-effector motion together with the reaction force-torque on the wrist-mounted sensor.

The pipeline follows the Graph Network Simulator~\citep{sanchez2020learning}, and parts of the library's infrastructure are adapted from MuJoCo~\citep{todorov2012mujoco} and Brax~\citep{freeman2021brax}.

\section{Library Design}
\libname~is organized into five modules: (1)\,a core module hosting the EPD stack and the infrastructure surrounding it; (2)\,an interface that unifies GNN and other backends, and provides a common protocol for calling the prediction step in downstream applications; (3)\,data and training utilities; (4)\,evaluation utilities;
and (5)\,applications including sampling-based MPC and state estimation within the peg insertion task. Table~\ref{tab:modules} summarizes the major modules, and Fig.~\ref{fig:pipeline} gives a conceptual overview of the framework.

\begin{table}[t]
  \centering
  \caption{\libname~modules.}
  \label{tab:modules}
  \begin{tabular}{llp{0.5\linewidth}}
    \toprule
    Role & Module & Description \\
    \midrule
    Core        & \texttt{graph\_sim}  & Scene parsing, graph building, GNN models, and contact backends. \\
    \midrule
    Interface   & \texttt{world\_model} & Common prediction call over the GNN, MuJoCo, and learned baselines. \\
    \midrule
    Data and    & \texttt{sim\_suite}  & Robotic manipulation scenes, including a replica of a real robot setup. \\
    training    & \texttt{data\_gen}   & Dataset generation and conversion. \\
    utilities   & \texttt{train}       & Preprocessing and training. \\
    \midrule
    Evaluation  & \texttt{prediction}  & Rollout and evaluation of trained models. \\
    \midrule
    Applications& \texttt{planning}    & Sampling-based model predictive control. \\
                & \texttt{estimation}  & Particle filter for pose estimation. \\
    \bottomrule
  \end{tabular}
\end{table}

\subsection{Scene and system representation}
\label{sec:scene}
Scenes are defined in the MuJoCo XML format (MJCF), which will be compiled into \texttt{mjModel} at runtime by the backends. The GNN backends further parse it into a \texttt{TensorContainer} for batched tensor operations. It stores the scene's static information, such as object geometries, kinematic chains, and physical attributes (e.g., masses, friction coefficients), imitating the \texttt{System} class of Brax\footnote{In fact, the framework was initially developed with JAX as a custom backend for the
Brax pipeline, so its scene and system APIs resemble
those of Brax and MuJoCo/MJX.}.

A batch of worlds is collated into a single world, the disjoint union of the individual scenes. Mesh vertex, face and body indices are offset accordingly, with the per-world counts stored alongside. This layout allows batching both a series of the same scene and various ones with different numbers of objects, so that training and inference can run the forward step on large batches.

Similar to Brax, the GNN backends describe the system state in maximal coordinates, i.e., 3-D positions and 4-D quaternions, instead of generalized coordinates used in MuJoCo, though the two coincide for floating bodies. For scenes with kinematic chains, such as the robot manipulation scene, only the motion and contacts of the robot end-effector are considered. The joint configuration of the arm is only for reference and computed from the predicted end-effector pose via inverse kinematics. Act-FIGNet optionally takes the joint positions and the inertial parameters of the arm links to compute the effective mass of its end-effector.

\subsection{GNN models}
\begin{figure}[t]
  \centering
  \begin{subfigure}{\linewidth}\centering
    \includegraphics{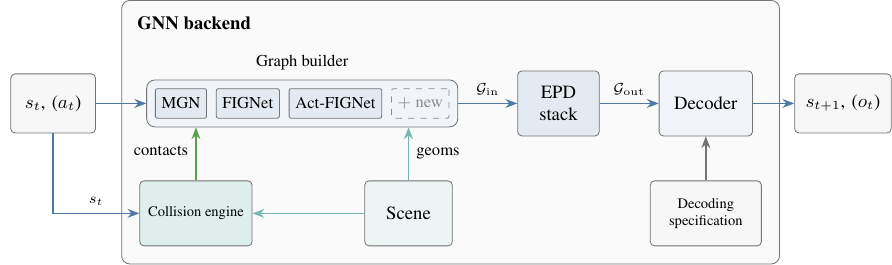}\caption{}
  \end{subfigure}\par\medskip
  \begin{subfigure}{\linewidth}\centering
    \includegraphics[width=0.9\linewidth]{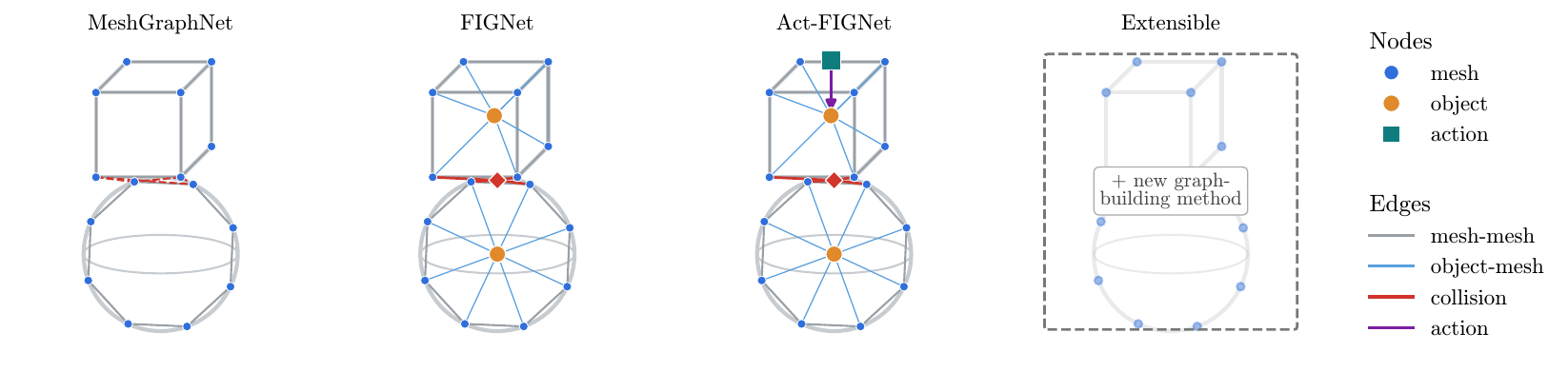}\caption{}
  \end{subfigure}
  \caption{GNN backends.
  \textbf{(a)}~The GNN models share one pipeline: an
  interchangeable graph builder parses the scene geometries, state, and optionally action into a graph, with contact edges
  from a collision engine; a decoder converts the output graph into the next state and, optionally, the force-torque observation according to a decoding specification.
  \textbf{(b)}~Different graph structures over a cube-sphere scene: MeshGraphNet
  uses mesh nodes and edges with node-level collisions; FIGNet introduces object nodes
  and face-interaction collision edges; Act-FIGNet adopts face interaction and integrates it with an action-conditional graph; additional graph building methods can be easily implemented within the pipeline.}
  \label{fig:gnn_backend}
\end{figure}

The GNN models share a common encode-process-decode architecture with configurable graph-building and decoding specifications. Models differ only in how the graph is built from the state and geometries and how it is decoded into the next state. Implementing a new model only requires its corresponding graph builder and decoding specification (Fig.~\ref{fig:gnn_backend}).

\paragraph{Collision detection}
Before building the graph, the collision engine first detects contacts based on the scene's geometries and current configuration. \libname~has two collision detection backends, \texttt{coal} and \texttt{collision-warp}. \texttt{coal} (formerly \texttt{hpp-fcl})~\citep{coalweb} is CPU-optimized and \texttt{collision-warp} uses NVIDIA Warp~\citep{warp2022} for GPU-accelerated contact query, whose narrow phase follows~\citep{ericson2004real}. In addition to the closest points between objects, they also return the mesh face pairs within a predefined margin. Under physically plausible object configurations, the two backends return the same contacts up to numerical noise and differ only in runtime, depending on the available hardware.

\paragraph{Graph building}
\label{sec:graph-building}
A method-specific graph builder parses the geometries (meshes), contacts and object states into a heterogeneous graph with typed nodes and typed edges. For example, FIGNet represents contacts with face-face edges, featuring additional object-vertex edges for message-passing efficiency, while MGN uses vertex-vertex edges for both the mesh topology and contacts.

Because a batch is already a disjoint union of worlds, the graph builder processes all worlds in a single pass and yields one graph with a disconnected subgraph per world. The builders use only PyTorch tensor operations, so the graph construction runs efficiently on the GPU.
\paragraph{Network}
The message passing is implemented with PyTorch Geometric~\citep{fey2019pyg}, using a heterogeneous convolution that also updates edge attributes. Network details are given in the respective work~\citep{pfaff2021meshgraphnet,allen2022fignet,yi2025learning,yi2026socket}.
\paragraph{Decoding/Post-processing}
This stage converts the decoded graph into object-level motion and, where applicable, force-torque predictions. Motion is either read out as 6-D (linear and angular) accelerations from the object nodes (Act-FIGNet) or fitted by SVD to the per-vertex predictions (FIGNet, MGN). Action-conditional models optionally predict force-torque, which is decoded either from the vertex nodes (MGN+, FIGNet+)\footnote{These are the action-augmented variants implemented as baselines in~\citep{yi2025learning}. They append control input into the node features and decode force-torque predictions.} or from the action-conditional edges (Act-FIGNet).
\paragraph{Training}
Before training, contacts and transformed mesh vertices are precomputed and stored. The data loader loads all episodes into memory and invokes the graph builder as during inference. The preprocessing and preload steps save repetitive computation and unpacking during data loading for faster training. During training, the network outputs are compared directly with the targets without decoding, since the data loader already converts the next states into network targets. Training uses PyTorch Lightning~\citepalias{lightning2019}.
\subsection{Improvements}
\paragraph{Simplified connections}
For FIGNet, experiments in~\citep{rubanova2024learning} show that skipping the vertex connections within the object improves efficiency with only little loss on accuracy. We include this improvement as a configurable option of FIGNet model. For MGN, the builder searches for nearest vertices around the contact witness points, which the collision engine already provides. Compared to the MGN reimplementation in~\citep{allen2022fignet,rubanova2024learning}, this search is more efficient and behaves similarly to their \textit{large radius} variant.
\paragraph{Large static meshes}
FIGNet represents the floor plane as two triangles that are much larger than the dynamic objects. To prevent them from dominating the normalizer's statistics, the graph builder clamps large displacement features of static vertices. The same clamping is applied to MGN, so the floor plane does not need to be subdivided into a dense mesh.
\paragraph{Deep penetration}
When deep penetrations occur in physically implausible configurations, \texttt{coal} only detects triangle pairs within the margin and misses those deeper than it. Consequently, the models lack the contact information needed to recover from penetrations caused by implausible initialization or accumulated model errors. To address this, \texttt{collision-warp} additionally detects the triangle pairs that are inside the other object's volume. Even with this information, some models still produce deep penetrations, while well-trained ones rarely do. Nevertheless, deep contact detection provides the information needed to recover from invalid states. This recovery is desirable in sampling-based filtering, where object states are sampled randomly.

\paragraph{Accelerated inference}
\label{sec:capture}
Planning and filtering evaluate many candidate states per step as a batch of worlds (Section~\ref{sec:graph-building}) in one forward pass, whose runtime is dominated by kernel-launch overhead rather than arithmetic for small scenes, such as the robotic manipulation scenes. This overhead is especially costly in MPC, where the number of sequential forward passes grows with the planning horizon and replanning frequency, both of which determine the planner's performance. To cut down the kernel-launch overhead, the predictor records the whole step, from graph building to decoding, as a CUDA graph and replays it with a single launch. However, this requires fixed tensor sizes; therefore, variable tensors like contacts and collision edges are padded to fixed capacities.

\begin{figure}[tb]
  \centering
  \includegraphics[width=\linewidth]{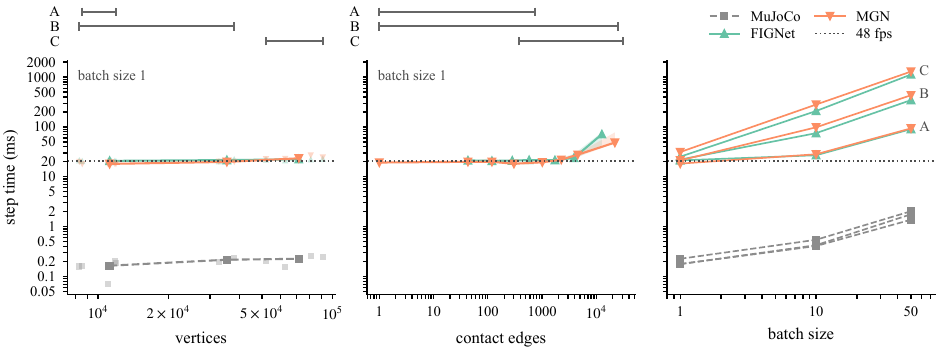}
  \caption{Step time on the MOVi test scenes (A, B and C for MOVi-A, -B and -C). \textbf{Left}: runtime in relation to the number of vertices in the scene. \textbf{Center}: runtime in relation to the number of contact edges. Results are aggregated over datasets and the strips above give the range of each dataset. \textbf{Right}: runtime over batch sizes across datasets. The dotted line is the reference time at 48 frames per second.}
  \label{fig:runtime}
\end{figure}

For the larger MOVi scenes, CUDA graph capture barely helps, but the pipeline's runtime for a single batch stays around 20\,ms for both FIGNet and MGN across MOVi-A/B/C. This is already faster than the roughly 100\,ms for MOVi-A and 350\,ms for MOVi-B reported by~\citet{allen2022fignet}. Fig.~\ref{fig:runtime} shows the runtime of the models.

\subsection{Analytic and learned baselines}
Within the context of robotic manipulation (peg insertion to be precise), several other predictive models are implemented as part of the previous work~\citep{yi2025learning,yi2026socket}, including system-identified MuJoCo, MLP, and system-identified MuJoCo combined with a residual network.
\paragraph{System identification}
The analytic baseline for the real-world recordings is MuJoCo running with the simulated replica of the real robot setup, with its parameters identified on recorded episodes. The parameters include joint damping, contact solver parameters (\texttt{solref}/\texttt{solimp}), friction, and the force controller gains. The controller gains and arm dynamics are first fitted on contact-free episodes, and the contact parameters are then fitted on episodes with contact. Both stages minimize the RMSE between the simulated and recorded poses and force-torque readings with a gradient-free optimizer.
\paragraph{MLP and residual network}
The MLP baseline is an ensemble of probabilistic MLPs (PETS~\citep{chua2018deep}). It predicts the next end-effector velocity and the force-torque reading from a short history of end-effector poses and velocities, the commanded wrench, and a learned embedding of the tool shape. The residual model uses the identified MuJoCo model as the physics prior, and an MLP corrects its predicted pose and force-torque reading given the end-effector state, the command, and the MuJoCo prediction.
\subsection{Predictive model interface}
The prediction interface abstracts the mapping from the current state and action to the next state, and wraps the GNN models, the analytic MuJoCo engine, and the learned baselines behind a common protocol. With this protocol, the downstream evaluation utilities and applications are backend-agnostic, so new predictive models can be easily integrated and compared directly on end-to-end task performance. First, the interface initializes a state from an observed history. Then it advances the state by one control interval with the prediction backend and given the action. For a rollout, it applies an action sequence and feeds each predicted state back as the next input.

\section{Dataset utilities}
The dataset utilities provide data for model training and evaluation and consist of two modules, \texttt{sim\_suite} and \texttt{data\_gen}, for dataset generation, visualization, and conversion. Whether a dataset comes from real-world recordings or from a simulator (PyBullet or MuJoCo), it is converted into a unified format, with scenes described as MJCF.

\begin{figure}[tbp]
  \centering
  \includegraphics{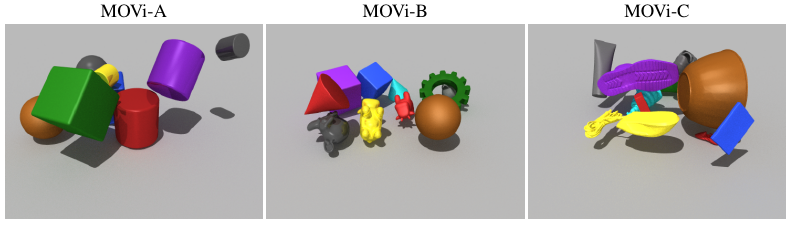}
  \caption{Kubric datasets.}
  \label{fig:movi}
\end{figure}

\subsection{Rigid-fall}
The \texttt{data\_gen} module adapts the Kubric data generator~\citep{greff2022kubric} that uses PyBullet~\citep{coumans2021}. It keeps the original MOVi-A/B/C scene sampling and physics simulation but drops the rendering utilities. MOVi-A contains convex primitive shapes like cube, cylinder and sphere in one of two sizes; MOVi-B includes more complex and even convex shapes, e.g., cone, torus, gear, teapot; MOVi-C uses objects from the \textit{Google Scanned Objects}~\citep{downs2022google} scaled to a random largest extent. Each scene selects 3 to 10 objects placed at random non-overlapping poses in the air and launched with a random horizontal velocity toward the scene center. MOVi-A and -B objects are randomly assigned a metal or rubber material that sets their friction, restitution and density, while MOVi-C objects keep their asset mass with fixed friction and restitution. During the episode simulation in PyBullet, the generator records every object's trajectory, velocity together with its physical attributes (e.g., mass, inertia etc.). The simulation time step and episode length are both adjustable. For consistency with~\citep{allen2022fignet,rubanova2024learning}, we also use the frame rate of 48\,fps and episode length of 96 to generate train/test datasets. The scenes are stored in the MJCF format, so that the same scene runs in all our backends including MuJoCo and GNN models. Fig.~\ref{fig:movi} shows scenes of the generated MOVi-A/B/C datasets.

\subsection{Robotic manipulation}
\begin{figure}[tbp]
  \centering
  \subcaptionbox{Real-world setup and its replica\label{fig:robot_real}}{\includegraphics{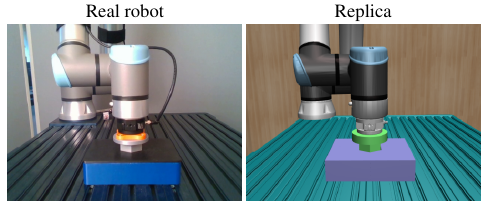}}\hfill
  \subcaptionbox{Simulation setup\label{fig:robot_sim}}{\includegraphics{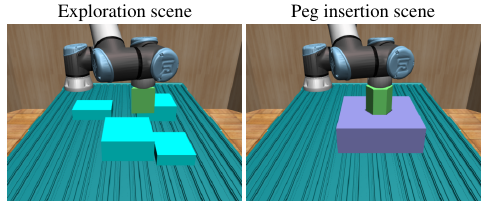}}
  \caption{Robot manipulation scenes.}\label{fig:robot}
\end{figure}

The \texttt{sim\_suite}\footnote{A previous version implemented this module as an additional robot within \texttt{robosuite}~\citep{zhu2020robosuite}, but a later refactoring extracted it into a lightweight standalone module. Its design is therefore inspired by \texttt{robosuite}, and some assets are copied directly from it.} module provides a simulated replica of our real-world setup, a UR10e robot with a wrist-mounted force-torque sensor. Two tool shapes, hexagonal and circular, can be mounted on the end-effector. The robot is mounted on a testbed with a hexagonal socket in front of it (Fig.~\ref{fig:robot_real}). The replica provides the MuJoCo scene that complements the real-world recordings, so that they can be replayed for training or evaluation, and is not used for data sampling. For simulation experiments that sample interaction data, \texttt{sim\_suite} offers a separate scene that shares the same robot and testbed with the replica but not its tool and socket (Fig.~\ref{fig:robot_sim}). This simulation setup offers conveniences that real-world recordings cannot, for example randomizing the geometries and materials of the objects on the testbed. Scene randomization and data sampling in simulation are described below.
\paragraph{Scenes} In simulation, the robot and testbed are identical to those of the real-world replica, and only the tool and static object shapes differ. There are four tool shapes: hexagon, circle, triangle, and square. The hexagon and circle tools differ from the real ones in geometric details and in dimensions. The static objects fixed on the testbed are boxes of random dimensions in the exploration scene (Fig.~\ref{fig:robot_sim}, left) and sockets matching the tool shapes with configurable margins in the peg insertion task (Fig.~\ref{fig:robot_sim}, right).
\paragraph{Sampling policies} When working with learned predictive models, especially GNNs, we observed that they can be very data efficient when trained with the data they need most. This motivated sampling data according to domain coverage. In the exploration scene, where the robot performs task-agnostic random interactions with the environment, actions are chosen from several behavioral patterns, including long presses, grinding, and sliding. The choice is informed by the statistics of the sampled episodes to increase the dataset's coverage of both the contact regimes and the action space.
\paragraph{Peg insertion task}
Each task instance is defined by a matching tool-socket pair with configurable fitting margins, and the objective is to minimize the Euclidean distance between the tool tip and the socket bottom. The observations are the tool and socket poses, and the action is a 6-D task-space wrench command normalized to $[-1, 1]$, which is then mapped into configurable force-torque scales. Here we use 10\,N for force and 1\,Nm for torque.

\section{Evaluation utilities}
This module provides tools to evaluate and demonstrate how well the models predict, in terms of accuracy and physical plausibility. Accuracy reflects fidelity and is measured by the multi-step rollout RMSE, which is the common metric for learned simulation, and the physical plausibility probes complement it by viewing the learned dynamics from a different perspective.
\subsection{Accuracy}
\begin{figure}[!htb]
  \centering
  \includegraphics{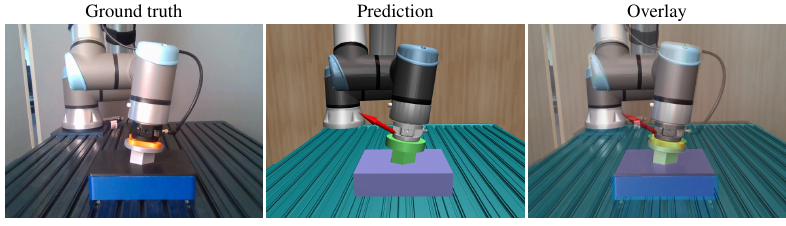}
  \caption{Act-FIGNet rollout on a real-robot recording. The prediction is rendered in the replica scene (center) and overlaid on the camera image (right). The predicted force is shown as a red arrow.}
  \label{fig:real}
\end{figure}

Accuracy is measured on multi-step rollouts against the ground truth. In the rigid fall scenes, the models predict object trajectories, and in the robotic manipulation scenes, they predict the tool motion and the reading of the wrist-mounted force-torque sensor.
\paragraph{Colliding object motion prediction}
On the Kubric MOVi datasets~\citep{greff2022kubric}, \libname\ predicts the motion of objects that fall under gravity and collide with each other, using the FIGNet or MeshGraphNet configuration. The prediction accuracy of these two models on the MOVi datasets is reported in Table~\ref{tab:accuracy}. Note that the models are trained on 1500 MOVi-A episodes for 300 epochs (roughly 350k optimization steps), whereas \citet{allen2022fignet} train on the same amount of data for more than 900 epochs (1M optimization steps). The reported results are from a single training seed per model and are therefore not identical to the original ones. In the following, \textit{FIGNet} refers to the model with omitted \textit{mesh-mesh} edges (i.e., the \textit{FIGNet*} variant in~\citep{rubanova2024learning}) while \textit{FIGNet-Full} the original one introduced in~\citep{allen2022fignet}, because we found that omitting them visibly improves OOD generalization, and significantly reduces training and inference cost.
\paragraph{Robot end-effector motion and force-torque prediction}
In the robotic manipulation scene with the UR10e arm, the library uses Act-FIGNet to predict the end-effector motion and the force-torque reading, conditioned on contact and the commanded wrench. Datasets are generated in simulation or converted from real-robot recordings into the same episode format. Fig.~\ref{fig:real} shows an Act-FIGNet rollout on a real-robot recording. Quantitative results as well as comparison with the baselines are reported in~\citep{yi2025learning}.
\subsection{Physical plausibility probe suite}
Trajectory accuracy, i.e., position and orientation RMSE, represents only one aspect of the prediction quality, since contact dynamics with multiple objects is highly sensitive to small perturbations, and a slight drift can lead to a large divergence later, not necessarily due to unphysical predictions. For example, MuJoCo would score poorly against ground truth generated by PyBullet, as shown in Table~\ref{tab:accuracy}, and vice versa, but there is no doubt that both simulators make physical predictions. To compliment the trajectory accuracy measurement, we develop a probe suite based on the rigid fall scene. It evaluates whether the predictions are physically plausible and to what extent the rigid-body dynamics is learned. More specifically, it reveals whether a predictor is internally consistent.

\begin{figure}[!t]
  \centering
  \includegraphics{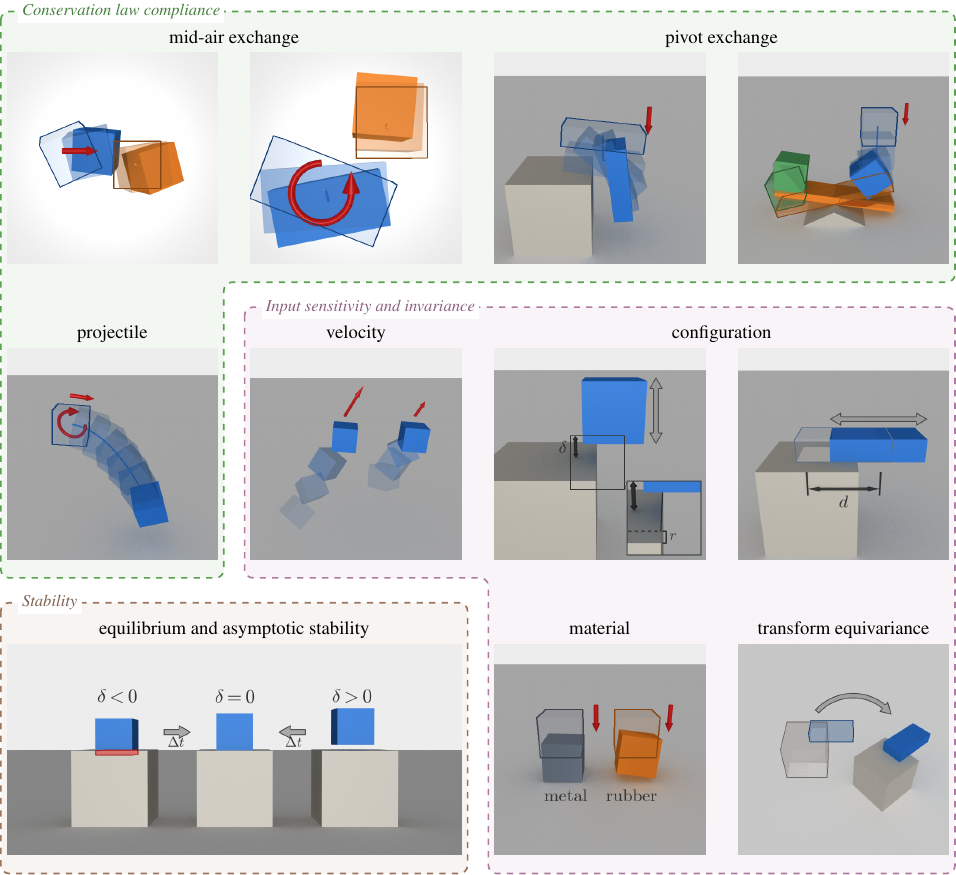}
  \caption{Physical plausibility probes. In the conservation law compliance probes, each panel shows the initial pose (outlined), intermediate poses (transparent) and the final expected pose (solid). Straight and circular arrows indicate the initial linear and angular velocity. Gray arrows indicate the interventions in the input sensitivity and invariance probes. In the stability probes, the cube is perturbed by $\delta$ and should return to the equilibrium state $\delta=0$ after some time $\Delta t$.}
  \label{fig:probes}
\end{figure}

The probes fall into three categories: conservation law compliance, input sensitivity and invariance, and stability.
Each probe sets up a simple scene consisting of cubes and bars (Fig.~\ref{fig:probes}). Unlike the trajectory accuracy metrics, the probes need no ground truth from another simulator or real-world recordings. Their metrics are computed from the model's own rollouts and derived from physical laws. Table~\ref{tab:probes} lists the probes with their metrics.
\paragraph{Conservation law compliance}
These probes test whether the predicted motion conserves the linear momentum $P$ and the angular momentum $L$ and does not gain energy $E$, first on a body in the air without contact and then across momentum exchange scenes between colliding bodies.

In the projectile probe, a spinning cube is launched in the air with non-zero linear and angular velocity. Without contact, its horizontal linear momentum, angular momentum about the center of mass, and total energy should stay constant. In addition, its vertical acceleration $a_z$ should equal gravity $g$.

The momentum-exchange probe is organized into two parts, namely exchange between two dynamic bodies in the air and exchange at a pivot.

For the former (mid-air exchange), both bodies are initialized in the air at the same height and time. Body 1 is initialized with linear and/or angular velocity and is launched towards body 2, which is initialized at rest. Shooting body 1 at different offsets from body 2's center of mass, or spinning it to hit body 2, covers all four forms of exchange between linear and angular momentum ($P\to P$, $P\to L$, $L\to P$, $L\to L$). The momentum lost by body 1 should be gained by body 2, while the total system energy dissipates due to collision. The metrics measure this transfer ratio, considering only the linear momentum in the horizontal plane and the angular momentum about the vertical axis.

Two scenes are tested for the latter (pivot exchange). In the toppling bar scene, a bar is dropped onto the support edge, and contacts should convert its linear momentum into angular momentum about the edge ($P\to L$). In the seesaw scene, a box is dropped onto the raised end of a bar resting on a wedge, causing the bar to launch another box resting on its other end ($P\to L\to P$). Through the lever arm, the momentum from the dropped box should be transferred to the rest of the seesaw, again without an energy gain. Note that the pivots, i.e., the supporting box and the wedge, are also dynamic objects rather than part of the static world, and any spurious pivot motion predicted by the simulator will strongly degrade the exchange ratio. The difficulty therefore increases from the toppling bar scene with two dynamic bodies to the seesaw with four.
\paragraph{Input sensitivity and invariance}
These probes sweep through each model input independently and test whether the prediction responds to the relevant inputs and ignores the irrelevant ones (Fig.~\ref{fig:probes}).

The velocity probe checks the model's sensitivity to the velocity inputs. It uniformly scales the linear and angular velocities of the history frames of a projectile and of a toppling bar by $s$. This is done by fixing the latest frame and shifting the history frames along the velocity direction. Since only gravity acts on the projectile, its vertical acceleration $a_z$ should stay at $g$. The angular acceleration $\alpha$ of the bar, caused by gravity acting through the lever arm about the support edge, should not change with $s$ either. Unlike the projectile in the previous probe, the projectile scene in this probe has only linear velocity and does not spin.

The configuration probe intervenes on the contact state and consists of two parts. The first part tests whether the model differentiates between the existence of contact edges ($\delta \le r$) and actual contact ($\delta \le 0$). More specifically, it tests whether the model learns a spurious correlation between the existence of contact edges and deceleration before the geometries even touch. To this end, it sweeps the gap $\delta$ between a cube and the support edge through the collision radius $r$. The acceleration of the cube should remain the same for $\delta>0$ until the geometries actually touch, even within the collision radius, where the graph already has collision edges. The metric is therefore the change in the predicted vertical acceleration relative to the case without contact edges, normalized by gravity: $\Delta a_z/g$. The second part checks whether the model converts gravity into angular acceleration about the pivot through the lever arm, i.e., the toppling effect. To this end, it sweeps the center offset $d$ (lever arm) of a bar resting on the edge. The angular acceleration $\alpha$ should stay zero until the center of mass of the bar passes the edge and grow with $d$ afterwards. Note that the support for both sweeps is static, unlike the dynamic ones used in the pivot exchange probes.

The material probe repeats a drop and a slide with different materials; the coefficient of restitution $e$ should increase with the material's restitution parameter, and the deceleration with its friction.

The transform-equivariance probe checks the model's equivariance to global rigid transformations and to the order of the bodies. It applies on the scenes rotation about the vertical axis and translation; then permutes the order of the bodies. Applying the transform $T$ on the input $x$ or on the rollout $f$ should give the same trajectory, i.e., $f(T x) = T f(x)$.
\paragraph{Stability}
These probes test whether the predictions converge to an equilibrium state (Fig.~\ref{fig:probes}) given different perturbations. The equilibrium probe places the cube at rest (no perturbation $\delta=0$) on the support, which is either a movable box or the static floor, and checks whether it stays at rest without drifting. The asymptotic-stability probe releases the cube slightly above the support ($\delta>0$) or slightly penetrating it ($\delta<0$) and checks whether the cube returns to equilibrium.

\begin{figure}[tb]
  \centering
  \includegraphics[width=\linewidth]{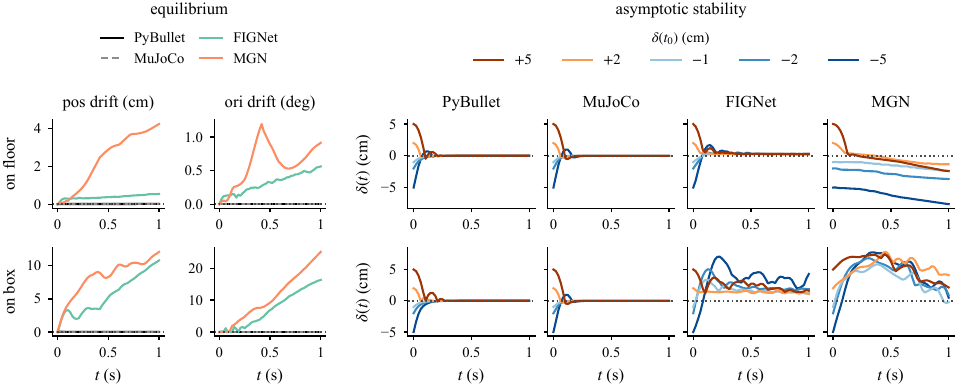}
  \caption{Stability probes over the rollout. \textbf{Equilibrium}: position and orientation drift of the cube from its initial pose without perturbation. \textbf{Asymptotic stability}: gap $\delta(t)$ of the cube to the support after being initialized at $\delta(t_0)$. Both probes are run with a movable box (bottom row) and with the static floor (top row) as the support.}
  \label{fig:probe_stability}
\end{figure}

\paragraph{Result analysis} We run the probes on MGN, FIGNet, and as references MuJoCo and PyBullet. Results of all probes are shown in Table~\ref{tab:probe_results}, and the results for input sensitivity sweep and stability are further illustrated in Fig.~\ref{fig:probe_sweeps} and Fig.~\ref{fig:probe_stability} respectively. Rendered videos of the probe results can be found in the open-source repository.

In the conservation law compliance probes, both FIGNet and MGN show mild violations of momentum and energy conservation. For the projectile without contact, both models predict spurious momenta with a slight energy loss. The same spurious momentum loss/gain also appears in the mid-air collision scene, where MGN conserves angular momentum worse than FIGNet. Neverthelss, the predictions of both models visually look physical. In the toppling pivot exchange scene, neither learned models fully convert linear to angular momentum as the analytic baselines do, but at least both convert it in the correct direction without energy gain and predictions look overall physical. When it comes to the most difficult seesaw scene, MGN barely transfers the linear momentum from one box to another through the lever arm, whereas FIGNet does, albeit again not completely. The visually unphysical prediction starts to appear in the probe as well: the pivot wedge in FIGNet bounces off the ground; In MGN, the plank instead sinks into the wedge.

In the input sensitivity probes, both models show flaws in one metric or another, but FIGNet seems to perform better overall. FIGNet responds mildly to the velocity scaling in a linear way, whereas MGN reacts more strongly and nonlinearly, but both stay close to the reference. In the $\delta$-sweep, both models predict spurious deceleration before the geometries touch. However, FIGNet appears to use the distance rather purely the existence of contact edges to predict deceleration. This can be seen from Fig.~\ref{fig:probe_sweeps}, where FIGNet's curve remains flat even within the collision radius until $\delta$ gets close to zero. In the $d$-sweep, both models fail to predict zero angular velocity when the lever arm for gravity to create toppling torque is zero. Material sweep shows that FIGNet learns the relation better, as its slopes are very close to those of PyBullet, whose data it was trained on. This would explain its higher accuracy in terms of trajectory prediction. For transform equivariance, both models deviate after the transformations. The deviations are larger for rotation than translation, even though random rotation around the vertical axis is used for data augmentation.

In the stability probes, it matters for the GNN models whether the support is dynamic (the box) or static (the floor). On the floor, FIGNet appears robust against vertical perturbations, including mesh penetrations, but its prediction drifts when unperturbed, especially in orientation. On the dynamic box, both models fail to converge or to return to the true equilibrium after perturbations. These results imply that the GNN models struggle to predict static states and constantly output small motions. This noise is amplified when one dynamic object is stacked on another, as the \textit{on box} row in Fig.~\ref{fig:probe_stability} shows. It might also partially account for the visual artifact observed in the seesaw scene. The noise in static scenes is likely due to the lack of static frames in the MOVi training data, where objects are constantly moving.
\begin{table}[t]
  \centering
  \caption{Physical plausibility probes. $P$, $L$ and $E$ are the linear, angular momentum and energy. $\epsilon_X=\Delta X/|X|$ is the relative drift of quantity $X$ over the rollout, $\rho_X=-\Delta X_2/\Delta X_1$ the transfer ratio of $X$ (linear/angular momentum) from body 1 to body 2, or from the dropped box to the rest of the seesaw, superscript $+/-$ denote after and before the impact, and $K$ the kinetic energy before the impact. $a_z$ and $g$ are the vertical and gravitational acceleration respectively, $\Delta a_z$ its change relative to the predicted $a_z$ outside the collision radius; $\alpha$ the angular acceleration about the pivot, $e=-v_z^+/v_z^-$ the measured restitution with the vertical velocity $v_z$, $a_s$ the sliding deceleration, $f$ the rollout prediction function, $T$ the transform, $t_0$ the rollout start and $\Delta t$ the rollout horizon.}
  \label{tab:probes}
  \small
  \begin{tabularx}{\linewidth}{@{}>{\raggedright\arraybackslash}p{0.15\linewidth}>{\raggedright\arraybackslash}p{0.18\linewidth}>{\raggedright\arraybackslash}p{0.2\linewidth}>{\raggedright\arraybackslash}X@{}}
    \toprule
    \emph{Conservation law compliance} & \emph{Scene} & \emph{Exchange} & \emph{Metric} \\
    \midrule
    Projectile & cube in the air & none & $\epsilon_P$, $\epsilon_L$, $\epsilon_E$, $a_z/g$ \\
    \addlinespace
    Mid-air exchange & cube-cube/bar-cube & $P\to P$, $P\to L$, $L\to P$, $L\to L$ & $\rho_P$, $\rho_L$, $\Delta E/K$ \\
    \addlinespace
    Pivot exchange & toppling bar & $P\to L$ & $L^+/L^-$, $\Delta E/K$ \\
                   & seesaw & $P\to L\to P$ & $\rho_L$, $\Delta E/K$ \\
    \midrule
    \emph{Input sensitivity and invariance} & \emph{Scene} & \emph{Swept input} & \\
    \midrule
    Velocity & cube in the air & linear velocity scale $s$ & $a_z/g$ \\
             & toppling bar & angular velocity scale $s$ & $\alpha(s)/\alpha(1)$ \\
    \addlinespace
    Configuration & cube over the support & gap to support $\delta$ & $\Delta a_z/g$ before touch \\
                  & bar on the edge & center offset $d$ & $\Delta\alpha/\Delta d$ \\
    \addlinespace
    Material & drop & restitution coefficient $e_m$ & $\Delta e/\Delta e_m$ \\
             & slide & friction coefficient $\mu$ & $\Delta a_s/\Delta\mu$ \\
    \addlinespace
    Transform equivariance & bar on the edge \newline mid-air impact of two cubes & rotation, translation, body order & $\|f(T x) - T f(x)\|$ in position and orientation \\
    \midrule
    \emph{Stability} & \emph{Scene} & \emph{Perturbation} & \\
    \midrule
    Equilibrium & cube on a box/floor & none & pose drift \\
    \addlinespace
    Asymptotic stability & cube on a box/floor & gap $\delta(t_0) \in [-5, 5]$\,cm & $\delta(t_0+\Delta t)$, $|v(t_0+\Delta t)|$ \\
    \bottomrule
  \end{tabularx}
\end{table}

\section{Applications in robotics}
Building on the backend-agnostic prediction interface, the predictive models can be used to solve contact-rich manipulation tasks, and the end-to-end task performance of different backends can be compared directly. In MPC, they serve as dynamics models that predict the outcomes of sampled action sequences to evaluate the objective. In state estimation, the same models serve as measurement models that predict the expected observations (motion and wrench) from a state hypothesis. The planner depends on the model's multi-step accuracy, whereas the estimator relies on its one-step accuracy.
\subsection{Model-based planning}
To demonstrate the model's multi-step prediction performance, we implement an MPC agent to solve a peg insertion task in simulation. A sampling-based optimizer (iCEM~\citep{pinneri2020sample}) adapted from \texttt{mbrl-lib}~\citep{pineda2021modular} is used to optimize the task objective as a function of action sequences. At each optimization step, each candidate action sequence is evaluated by predicting its outcome over the planning horizon with the predictive model. The predicted states are compared against the target state defined in the objective function, such that the selected actions minimize the difference between the target and predicted states. The MPC results are detailed in previous work~\citep{yi2025learning}.

\subsection{Pose estimation}
\begin{figure}[!htb]
  \centering
  \includegraphics{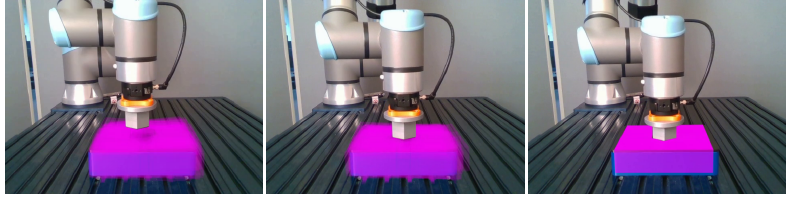}
  \caption{Socket pose estimation on the real robot. \textbf{Left}: at the start. \textbf{Center}: shortly after the first contact. \textbf{Right}: at convergence. The purple overlay renders the socket at the particle poses.}
  \label{fig:estim}
\end{figure}

Since the models predict robot end-effector motion and wrench readings, they can serve as measurement models by comparing the predictions with the observed sensory feedback, i.e., calculating the likelihood of a hidden state given proprioceptive and wrench measurements. Within the peg insertion task, we demonstrate how to combine the predictive models with a particle filter to estimate the socket 6-D pose. Details are given in~\citep{yi2026socket}. Fig.~\ref{fig:estim} shows an estimation run on the real robot.

\begin{table}[t]
  \centering
  \caption{Rollout accuracy of the implemented models reported as 50-step pose RMSE. All GNNs are trained on MOVi-A. Generalization to OOD geometries are measured with MOVi-B and MOVi-C. Ground truth is given by PyBullet and MuJoCo (without system identification) is given for reference.}
  \label{tab:accuracy}
  \begin{tabular}{lcccccc}
    \toprule
    & \multicolumn{2}{c}{MOVi-A} & \multicolumn{2}{c}{MOVi-B (OOD)} & \multicolumn{2}{c}{MOVi-C (OOD)} \\
    \cmidrule(lr){2-3} \cmidrule(lr){4-5} \cmidrule(lr){6-7}
    Model & Pos. (m) & Ori. (deg) & Pos. (m) & Ori. (deg) & Pos. (m) & Ori. (deg) \\
    \midrule
    \multicolumn{7}{l}{\emph{Small models (latent size 64, 6 message-passing steps)}} \\
    MGN & 0.267 & 29.82 & 0.356 & 34.96 & 0.642 & 40.85 \\
    FIGNet       & 0.198 & 24.55 & 0.259 & 30.32 & 0.555 & 38.92 \\
    FIGNet-Full  & 0.186 & 22.76 & 0.277 & 29.35 & 0.686 & 37.71 \\
    \midrule
    \multicolumn{7}{l}{\emph{Full-scale models (latent size 128, 10 message-passing steps) }} \\
    MGN & 0.227 & 25.72 & 0.398 & 38.22 & 0.686 & 45.50 \\
    FIGNet       & 0.166 & 22.02 & 0.254 & 29.91 & 0.590 & 37.97 \\
    FIGNet-Full  & 0.155 & 20.58 & 0.350 & 35.30 & 0.697 & 43.73 \\
    \midrule
    MuJoCo       & 0.392 & 34.20 & 0.363 & 32.48 & 0.473 & 29.51 \\
    \bottomrule
  \end{tabular}
\end{table}

\begin{table}[t]
  \centering
  \newcommand{\probehorizon}{1}
\newcommand{\proberesults}{%
\begin{tabular}{@{}llrrrrr@{}}
\toprule
Probe & Metric & Ref. & PyBullet & MuJoCo & FIGNet & MGN \\
\midrule
\multicolumn{7}{@{}l}{\emph{Conservation law compliance}} \\
Projectile & $\epsilon_P$ (\%) & 0 & 0.0 & 0.0 & 2.3 & 0.4 \\
 & $\epsilon_L$ (\%) & 0 & 0.0 & 0.0 & 1.4 & 5.9 \\
 & $\epsilon_E$ (\%) & 0 & 0.0 & 0.0 & \textminus{}0.6 & \textminus{}0.8 \\
 & $a_z/g$ & 1 & 1.00 & 1.00 & 1.00 & 0.91 \\
Mid-air exchange & $\rho_P$ & 1 & 1.00 & 1.00 & [0.81, 1.11] & [\textminus{}0.18, 1.43] \\
 & $\rho_L$ & 1 & ${\sim}$1.01 & 1.00 & [0.96, 2.57] & [\textminus{}1.65, 14.40] \\
 & $\Delta E/K$ (\%) & $\le 0$ & \textminus{}13.5 & \textminus{}19.8 & \textminus{}1.3 & \textminus{}3.0 \\
Pivot exchange & & & & & & \\
\quad toppling bar & $L^+/L^-$ & 1 & 0.98 & 1.04 & 0.59 & 0.78 \\
\quad seesaw & $\rho_L$ & 1 & 1.06 & 1.09 & 0.50 & 0.08 \\
\quad all scenes & $\Delta E/K$ (\%) & $\le 0$ & \textminus{}30.3 & \textminus{}45.9 & \textminus{}46.0 & \textminus{}88.0 \\
\midrule
\multicolumn{7}{@{}l}{\emph{Input sensitivity and invariance}} \\
Velocity & $a_z/g$ & 1 & 1.00 & 1.00 & [0.97, 1.02] & [0.95, 0.99] \\
 & $\alpha(s)/\alpha(1)$ & 1 & ${\sim}$1.00 & ${\sim}$1.00 & [1.00, 1.42] & [\textminus{}0.06, 6.93] \\
Configuration & $\Delta a_z/g$ (\%) & 0 & 0.0 & 0.0 & 8.3 & 55.7 \\
 & $\Delta\alpha/\Delta d$ & $>0$ & 5.54 & 5.15 & 13.27 & 4.74 \\
Material & $\Delta e/\Delta e_m$ & $>0$ & 0.42 & 0.00 & 0.34 & 0.54 \\
 & $\Delta a_s/\Delta\mu$ & $>0$ & 2.93 & 9.58 & 3.00 & 1.06 \\
Transform equivariance & & & & & & \\
\quad rotation & pos. diff. (mm) & 0 & 0.5 & 0.3 & 10.8 & 15.0 \\
 & ori. diff. (deg) & 0 & 0.1 & 0.1 & 1.8 & 2.2 \\
\quad translation & pos. diff. (mm) & 0 & 0.3 & 0.0 & 5.7 & 10.4 \\
 & ori. diff. (deg) & 0 & 0.1 & 0.0 & 1.6 & 1.6 \\
\quad body order & pos. diff. (mm) & 0 & 0.0 & 0.0 & 6.6 & 7.0 \\
 & ori. diff. (deg) & 0 & 0.0 & 0.0 & 1.1 & 1.4 \\
\midrule
\multicolumn{7}{@{}l}{\emph{Stability}} \\
Equilibrium & & & & & & \\
\quad on floor & pos. drift (mm) & 0 & 0.1 & 0.1 & 7.1 & 35.1 \\
 & ori. drift (deg) & 0 & 0.0 & 0.0 & 0.5 & 1.5 \\
\quad on box & pos. drift (mm) & 0 & 0.2 & 0.2 & 111.4 & 96.6 \\
 & ori. drift (deg) & 0 & 0.0 & 0.0 & 16.9 & 24.3 \\
Asymptotic stability & & & & & & \\
\quad on floor & $\delta(t_0+\Delta t)$ (mm) & 0 & 0.0 & \textminus{}0.1 & [2.4, 3.2] & [\textminus{}68.2, \textminus{}11.7] \\
 & $|v(t_0+\Delta t)|$ (mm/s) & 0 & 0.0 & 0.2 & 17.5 & 56.2 \\
\quad on box & $\delta(t_0+\Delta t)$ (mm) & 0 & 0.0 & \textminus{}0.2 & [8.9, 52.4] & [\textminus{}13.6, 46.2] \\
 & $|v(t_0+\Delta t)|$ (mm/s) & 0 & 0.1 & 0.5 & 339.9 & 471.2 \\
\bottomrule
\end{tabular}}

  \caption{Probe results. The minimum and maximum over the sweep are given in ranges. PyBullet and MuJoCo are references. MuJoCo has no restitution coefficient, so its $e_m$ sweep is skipped. We use $\Delta t=\probehorizon$\,s in the stability probes.}
  \label{tab:probe_results}
  \small
  \proberesults
\end{table}

\begin{figure}[tb]
  \centering
  \includegraphics[width=\linewidth]{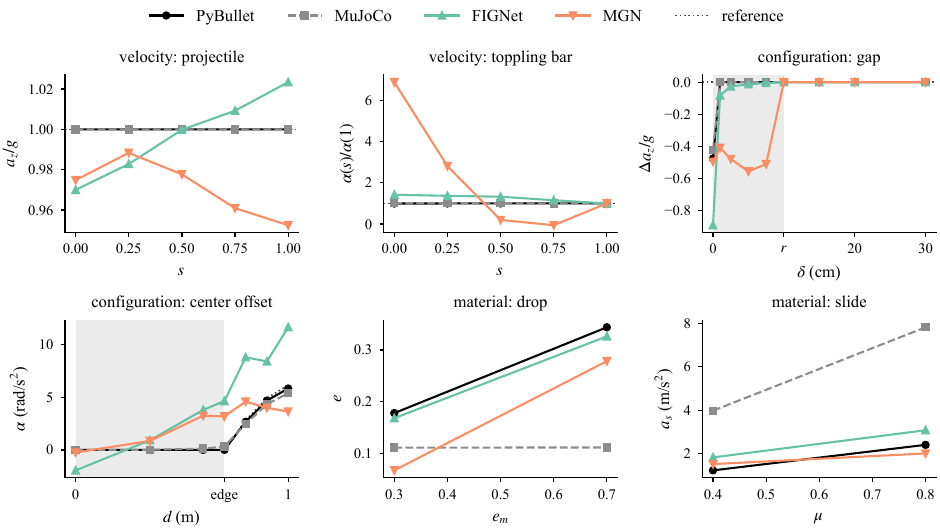}
  \caption{Input sensitivity probes over the swept input. The shaded bands in $\delta$- and $d$-sweep indicate the collision radius $r$ and the center offsets between the bar and the support edge. The dotted line gives an ideal reference for physically plausible prediction.}
  \label{fig:probe_sweeps}
\end{figure}

\section{Limitations}
\paragraph{Model implementations} \libname\ currently only offers the implementations of MeshGraphNet, FIGNet and Act-FIGNet, which all rely on the same message-passing scheme, i.e., the same graph convolution. More sophisticated graph convolution methods from the GNN community, such as those with vectorized messages, are not yet supported. Extensions are left for future versions.

\paragraph{Scenes} The supported scenes are limited to rigid objects falling under gravity and a robot arm (UR10e) interacting with static objects. Transferring to other robot structures is supported by design but not yet tested. Contacts of the articulated links are not considered either, because the graph encodes only contact constraints and not the those imposed by joints. These are limitations of the respective GNN-based methods as much as of \libname.

\paragraph{Runtime} The runtime is bounded by the network size, i.e., the latent dimension size and the number of message-passing steps set by the method. For larger scenes, the network's forward pass dominates, with little room for speedup from the implementation side.

\section{Discussion}

\paragraph{Contact anticipation} Unlike analytic simulators, which resolve contact as a constraint at the current step, the learned models need to predict the deceleration before the geometries collide. Therefore, FIGNet already predicts the impact prior to the actual collision (see $\delta$-sweep in Fig.~\ref{fig:probe_sweeps}). This anticipating behavior is justifiable, since how early the impact must be predicted depends on the temporal resolution of the training data. MGN, on the other hand, seems to find a shortcut by predicting deceleration from whether collision edges exist.
\paragraph{Mesh dependence} In experiments not reported here, we also found that the GNN models depend heavily on the mesh structure, and more so for the larger models. Even for the same shape, a cube for instance, a different mesh resolution leads to vastly different outputs. It appears that not the resolution itself matters, but how much it differs from ones in the training set. The effects of mesh resolution/structure on these models need further investigation, which should perhaps be included in the \textit{input sensitivity} probes. This observation also motivates models that do not rely on the mesh structure, for example SDF-based methods such as~\citep{rubanova2024learning}.
\paragraph{Physical plausibility and task performance} The probe suite currently runs only on the rigid-fall scenes. It remains open how to extend it systematically to robotic manipulation, and whether physical plausibility is necessary for tasks such as model-based control and state estimation. The results in~\citep{yi2025learning,yi2026socket} show that prediction accuracy correlates with performance on these tasks, while MuJoCo, which scores perfectly in the probes, performs poorly on them. This suggests that physical plausibility alone might not be sufficient.

\section*{Acknowledgments}
Until 30 September 2024, this work was carried out as part of the ChargePal
project through a grant of the German Federal Ministry for Economic Affairs and
Climate Action (BMWK) with the grant number 01ME19003D. We thank Yulia Rubanova for her valuable advice on the FIGNet model
implementation.

\bibliographystyle{plainnat}
\bibliography{references}

\begin{thebibliography}{20}
\providecommand{\natexlab}[1]{#1}
\providecommand{\url}[1]{\texttt{#1}}
\expandafter\ifx\csname urlstyle\endcsname\relax
  \providecommand{\doi}[1]{doi: #1}\else
  \providecommand{\doi}{doi: \begingroup \urlstyle{rm}\Url}\fi

\bibitem[Allen et~al.(2023)Allen, Rubanova, Lopez-Guevara, Whitney, Sanchez-Gonzalez, Battaglia, and Pfaff]{allen2022fignet}
Kelsey~R. Allen, Yulia Rubanova, Tatiana Lopez-Guevara, William Whitney, Alvaro Sanchez-Gonzalez, Peter Battaglia, and Tobias Pfaff.
\newblock Learning rigid dynamics with face interaction graph networks.
\newblock In \emph{International Conference on Learning Representations (ICLR)}, 2023.

\bibitem[Chua et~al.(2018)Chua, Calandra, McAllister, and Levine]{chua2018deep}
Kurtland Chua, Roberto Calandra, Rowan McAllister, and Sergey Levine.
\newblock Deep reinforcement learning in a handful of trials using probabilistic dynamics models.
\newblock In \emph{Advances in Neural Information Processing Systems (NeurIPS)}, 2018.

\bibitem[Coumans and Bai(2021)]{coumans2021}
Erwin Coumans and Yunfei Bai.
\newblock {PyBullet}, a {Python} module for physics simulation for games, robotics and machine learning.
\newblock \url{https://pybullet.org}, 2021.

\bibitem[Downs et~al.(2022)Downs, Francis, Koenig, Kinman, Hickman, Reymann, McHugh, and Vanhoucke]{downs2022google}
Laura Downs, Anthony Francis, Nate Koenig, Brandon Kinman, Ryan Hickman, Krista Reymann, Thomas~B. McHugh, and Vincent Vanhoucke.
\newblock {Google Scanned Objects}: A high-quality dataset of {3D} scanned household items.
\newblock In \emph{IEEE International Conference on Robotics and Automation (ICRA)}, 2022.

\bibitem[Ericson(2004)]{ericson2004real}
Christer Ericson.
\newblock \emph{Real-time collision detection}.
\newblock Crc Press, 2004.

\bibitem[Falcon and {The PyTorch Lightning team}(2019)]{lightning2019}
William Falcon and {The PyTorch Lightning team}.
\newblock {PyTorch Lightning}.
\newblock \url{https://github.com/Lightning-AI/lightning}, 2019.

\bibitem[Fey and Lenssen(2019)]{fey2019pyg}
Matthias Fey and Jan~Eric Lenssen.
\newblock Fast graph representation learning with {PyTorch Geometric}.
\newblock In \emph{ICLR Workshop on Representation Learning on Graphs and Manifolds}, 2019.

\bibitem[Freeman et~al.(2021)Freeman, Frey, Raichuk, Girgin, Mordatch, and Bachem]{freeman2021brax}
C.~Daniel Freeman, Erik Frey, Anton Raichuk, Sertan Girgin, Igor Mordatch, and Olivier Bachem.
\newblock Brax -- a differentiable physics engine for large scale rigid body simulation.
\newblock \url{http://github.com/google/brax}, 2021.

\bibitem[Greff et~al.(2022)Greff, Belletti, Beyer, et~al.]{greff2022kubric}
Klaus Greff, Francois Belletti, Lucas Beyer, et~al.
\newblock Kubric: A scalable dataset generator.
\newblock In \emph{IEEE/CVF Conference on Computer Vision and Pattern Recognition (CVPR)}, 2022.

\bibitem[Macklin(2022)]{warp2022}
Miles Macklin.
\newblock Warp: A high-performance {Python} framework for {GPU} simulation and graphics.
\newblock NVIDIA GPU Technology Conference (GTC), \url{https://github.com/NVIDIA/warp}, 2022.

\bibitem[Pan et~al.(2024)Pan, Chitta, Manocha, Lamiraux, Mirabel, Carpentier, Montaut, et~al.]{coalweb}
Jia Pan, Sachin Chitta, Dinesh Manocha, Florent Lamiraux, Joseph Mirabel, Justin Carpentier, Louis Montaut, et~al.
\newblock Coal: an extension of the {Flexible Collision Library}.
\newblock \url{https://github.com/coal-library/coal}, 2024.

\bibitem[Pfaff et~al.(2021)Pfaff, Fortunato, Sanchez-Gonzalez, and Battaglia]{pfaff2021meshgraphnet}
Tobias Pfaff, Meire Fortunato, Alvaro Sanchez-Gonzalez, and Peter~W. Battaglia.
\newblock Learning mesh-based simulation with graph networks.
\newblock In \emph{International Conference on Learning Representations (ICLR)}, 2021.

\bibitem[Pineda et~al.(2021)Pineda, Amos, Zhang, Lambert, and Calandra]{pineda2021modular}
Luis Pineda, Brandon Amos, Amy Zhang, Nathan~O. Lambert, and Roberto Calandra.
\newblock {MBRL-Lib}: {A} modular library for model-based reinforcement learning.
\newblock \emph{arXiv preprint arXiv:2104.10159}, 2021.

\bibitem[Pinneri et~al.(2021)Pinneri, Sawant, Blaes, Achterhold, St{\"u}ckler, Rol{\'\i}nek, and Martius]{pinneri2020sample}
Cristina Pinneri, Shambhuraj Sawant, Sebastian Blaes, Jan Achterhold, J{\"o}rg St{\"u}ckler, Michal Rol{\'\i}nek, and Georg Martius.
\newblock Sample-efficient cross-entropy method for real-time planning.
\newblock In \emph{Conference on Robot Learning (CoRL)}, 2021.

\bibitem[Rubanova et~al.(2024)Rubanova, Lopez-Guevara, Allen, Whitney, Stachenfeld, and Pfaff]{rubanova2024learning}
Yulia Rubanova, Tatiana Lopez-Guevara, Kelsey~R. Allen, William~F. Whitney, Kimberly Stachenfeld, and Tobias Pfaff.
\newblock Learning rigid-body simulators over implicit shapes for large-scale scenes and vision.
\newblock In \emph{Advances in Neural Information Processing Systems (NeurIPS)}, 2024.

\bibitem[Sanchez-Gonzalez et~al.(2020)Sanchez-Gonzalez, Godwin, Pfaff, Ying, Leskovec, and Battaglia]{sanchez2020learning}
Alvaro Sanchez-Gonzalez, Jonathan Godwin, Tobias Pfaff, Rex Ying, Jure Leskovec, and Peter~W. Battaglia.
\newblock Learning to simulate complex physics with graph networks.
\newblock In \emph{International Conference on Machine Learning (ICML)}, 2020.

\bibitem[Todorov et~al.(2012)Todorov, Erez, and Tassa]{todorov2012mujoco}
Emanuel Todorov, Tom Erez, and Yuval Tassa.
\newblock {MuJoCo}: A physics engine for model-based control.
\newblock In \emph{IEEE/RSJ International Conference on Intelligent Robots and Systems (IROS)}, 2012.

\bibitem[Yi et~al.(2025)Yi, Hertzberg, and Atzmueller]{yi2025learning}
Zongyao Yi, Joachim Hertzberg, and Martin Atzmueller.
\newblock Learning contact dynamics through touching: Action-conditional graph neural networks for robotic peg insertion.
\newblock \emph{arXiv preprint arXiv:2509.12151}, 2025.

\bibitem[Yi et~al.(2026)Yi, Hertzberg, and Atzmueller]{yi2026socket}
Zongyao Yi, Joachim Hertzberg, and Martin Atzmueller.
\newblock Pose estimation for peg insertion from proprioceptive and haptic feedback via learned contact-conditional measurement models.
\newblock \emph{arXiv preprint arXiv:2611.39633}, 2026.

\bibitem[Zhu et~al.(2020)Zhu, Wong, Mandlekar, and Mart{\'{\i}}n{-}Mart{\'{\i}}n]{zhu2020robosuite}
Yuke Zhu, Josiah Wong, Ajay Mandlekar, and Roberto Mart{\'{\i}}n{-}Mart{\'{\i}}n.
\newblock robosuite: {A} modular simulation framework and benchmark for robot learning.
\newblock \emph{arXiv preprint arXiv:2009.12293}, 2020.

\end{thebibliography}

\end{document}